\documentclass[]{fairmeta}
\usepackage{lineno}
\usepackage{calc}
\usepackage{amsmath}
\usepackage{caption}
\usepackage{multirow}
\usepackage{amsfonts}
\usepackage{xspace}
\usepackage[font=footnotesize]{subcaption}
\usepackage{booktabs}
\usepackage{pdfpages}
\usepackage{xcolor}
\usepackage{tabularx}
\usepackage{bbm}
\usepackage{graphicx}
\usepackage{algorithm}
\usepackage{enumitem}
\usepackage{pifont}

\usepackage{microtype}
\usepackage{hyperref}
\usepackage{url}
\usepackage{booktabs}
\usepackage{graphicx}
\usepackage{xspace}
\usepackage{subcaption}
\usepackage{amsmath}
\usepackage{wrapfig}
\usepackage{longtable}
\usepackage{booktabs}
\usepackage{enumitem}
\usepackage{multirow}

\usepackage[export]{adjustbox}

\usepackage{cleveref}
\usepackage{algpseudocode}
\usepackage{amssymb}
\usepackage{makecell}

\newcommand{\ourmethod}{\text{LoopDistill}\xspace}

\usepackage{xcolor}
\newcommand{\rebuttal}[1]{\textcolor{black}{#1}}

\title{
\ourmethod: Student-Aware Knowledge Distillation for Looped Language Models
}

\author{Yucheng Zhang$^{1,\dagger}$}
\author{Yuhang Zhou$^2$}
\author{Bo Peng$^2$}
\author{Yifan Wu$^2$}
\author{Zhuokai Zhao$^2$}
\author{Serena Li$^2$}
\author{Bruno Ribeiro$^1$}
\author{Lizhu Zhang$^2$}
\author{Mingyi Wang$^2$}

\affiliation{$^1$Purdue University, $^2$Meta AI}

\contribution[\dagger]{Work done during internship at Meta}

\abstract{Looped language models (LoopLMs) increase effective depth by
repeatedly applying shared Transformer blocks, offering a
parameter-efficient approach to reasoning.
While knowledge distillation provides a promising way for
further enhancing their reasoning capabilities, conventional
distillation does not explicitly account for their recurrent
computation.
In particular, readouts at different recurrent depths can
generate reasoning trajectories with different lengths and
structures.
A single teacher trajectory may therefore provide uneven
supervision across loops, while training only the final readout
leaves intermediate loops without direct reasoning supervision.
We introduce \ourmethod, a student-aware distillation framework
that leverages trajectories generated at selected recurrent
depths to construct depth-specific supervision targets.
Each selected loop is supervised with a target adapted to its
own reasoning behavior, while final-loop-anchored gradient
alignment mitigates interference among depth-specific
learning objectives.
We evaluate \ourmethod on four mathematical reasoning benchmarks
(AIME24, AIME25, AIME26, and OlympiadBench) and one code
generation benchmark (LiveCodeBench v5), using Ouro-2.6B-Base
as the student and Qwen3-30B-A3B or gpt-oss-20B as the teacher.
Across the five benchmarks, \ourmethod achieves the highest
average score with both teachers, outperforming the strongest
baseline by 12.7 and 3.5 percentage points with Qwen3-30B-A3B
and gpt-oss-20B, respectively.}

\date{\today}
\correspondence{Yucheng Zhang (\email{zhan4332@purdue.edu}), Mingyi Wang (\email{mingywang@meta.com})\\\\}

\begin{document}

\maketitle

\section{Introduction}
\label{sec:introduction}

Recent advances in language model reasoning have increasingly explored \emph{latent computation} as an alternative to scaling reasoning through explicit chain-of-thought (CoT) generation.
Among these approaches, \emph{looped language models} (LoopLMs) repeatedly apply shared Transformer blocks to update hidden representations during token prediction~\citep{geiping2026scaling,saunshi2025reasoning,zhu2025scaling,marchenko2026closing,yao2026arloop,park2026loopus,yang2026loopcoder}. This recurrent computation increases effective depth without a proportional increase in parameter count.
Recent LoopLMs have achieved reasoning performance comparable to that of conventional LLMs with substantially more parameters \citep{zhu2025scaling,yang2026loopcoderv2loopefficienttesttime}, highlighting recurrent depth as a promising axis for scaling language model reasoning.

At the same time, \emph{knowledge distillation}~\citep{kim2016sequence} has become an important
paradigm for transferring the reasoning capabilities of large language
models (LLMs) to smaller students.
In reasoning distillation, a teacher typically generates step-by-step
chain-of-thought (CoT) trajectories that supervise the student
\citep{magister2023teaching,shridhar2023distilling}.
Yet these trajectories are drawn from the teacher's distribution: during
training, the student learns to continue teacher-generated prefixes,
whereas at inference it must continue its own outputs.
This distribution mismatch has motivated methods that incorporate
student-generated sequences into distillation
\citep{agarwal2024onpolicydistillationlanguagemodels,ko2024distillm}.
In reasoning tasks, the usefulness of a teacher trajectory likewise
depends on its alignment with the student's current capabilities and
generation behavior
\citep{li2025smallmodelsstrugglelearn,yang2026reasoningtrajectoriesteachstudents}.
Together, these findings motivate adapting reasoning supervision to the
student's own trajectories.

\begin{figure}[t]
    \centering
    \includegraphics[width=0.9\linewidth]{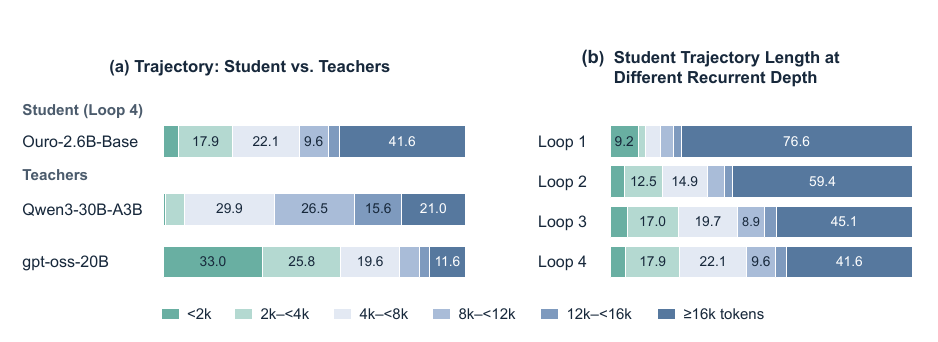}

    {\phantomsubcaption\label{fig:length_student_teacher}}
    {\phantomsubcaption\label{fig:length_across_loops}}

    \caption{%
        Generation-length distributions on DAPO-Math-8k-Stratified.
        \textbf{(a)} compares trajectories from Ouro-2.6B-Base at Loop~4
        with those from both teachers.
        \textbf{(b)} compares student trajectories generated at fixed exit
        depths from Loop~1 to Loop~4.
        Length varies both between teachers and the student and across
        the student's recurrent depths, motivating loop-specific rewriting.
    }
    \label{fig:length_distributions}
\end{figure}

This concern is especially relevant for LoopLMs. A conventional teacher generates its reasoning through explicit tokens, whereas a LoopLM repeatedly applies shared parameters and can produce different trajectories at different recurrent depths \citep{zhu2025scaling,popescu2026loopedlanguagemodelsimprove}.
On DAPO-Math-8k-Stratified \citep{yu2025dapoopensourcellmreinforcement}, the student's output-length distribution differs from those of both teachers (\Cref{fig:length_student_teacher}) and changes across readout depths (\Cref{fig:length_across_loops}). 
The teachers also differ: gpt-oss-20b~\citep{openai2025gptoss120bgptoss20bmodel} places substantial mass on trajectories under 4k tokens and on those reaching the 16k-token generation limit, whereas Qwen3-30B-A3B~\citep{yang2025qwen3technicalreport} has more trajectories at intermediate lengths (\Cref{fig:length_student_teacher}). 
Consistent with the concern that teacher trajectories may be unsuitable
for the student, direct distillation from gpt-oss-20b reduces accuracy below the Ouro-2.6B-Base model on all four mathematical benchmarks (\Cref{tab:main_results}). 
These observations motivate \emph{student-aware distillation}: constructing teacher supervision that remains correct while better matching the reasoning trajectories the student naturally generates. 

How to effectively distill reasoning into LoopLMs remains
relatively underexplored.
While recent studies have investigated supervision strategies
that account for recurrent computation
\citep{bae2025relaxed,yu2026enhancing,fan2026bridging,williams2026prioritize},
they largely overlook a key challenge in distilling a stronger
teacher LLM into a pretrained LoopLM:
the mismatch between teacher and student reasoning
distributions can vary across the student's recurrent loops.

In this work, we study \emph{student-aware reasoning distillation
for looped language models}.
Our key insight is that effective distillation should account
for both the student's reasoning behavior at different recurrent
depths and the interactions among depth-specific learning objectives.
To this end, we introduce \ourmethod, a distillation framework
that adapts both the supervision targets and the training
objectives to the recurrent computation of a LoopLM.
At its core is \textbf{trajectory adaptation}, which leverages
student-generated reasoning trajectories at different recurrent
depths to guide the teacher in constructing correct,
depth-specific supervision targets.

To exploit these depth-specific targets, we introduce
\textbf{multi-loop supervision}, which directly supervises
intermediate and final loops with their corresponding adapted
trajectories, rather than supervising only the final loop.
However, since different loops share the same model parameters,
their learning objectives may induce conflicting gradients.
We therefore introduce \textbf{final-loop-anchored gradient
alignment} to mitigate such conflicts while preserving the
optimization direction of the final-loop objective.
Together, these components enable \ourmethod to adapt both
what to teach and how to supervise a looped student.

We evaluate \ourmethod on four mathematical reasoning benchmarks and one code generation benchmark, using Ouro-2.6B-Base as the looped student and Qwen3-30B-A3B or gpt-oss-20B as the teacher.
\ourmethod achieves the highest average score with both teachers.
With Qwen3-30B-A3B, it reaches an average of 63.0\%, 12.7 percentage points above the strongest baseline, and ranks first on every individual benchmark, with margins of up to 14.4 points.
With gpt-oss-20B, it reaches an average of 46.0\%, 3.5 points above the strongest baseline.

In summary, our main contributions are as follows:
\begin{itemize}
    \item We introduce \ourmethod, a student-aware distillation
    framework for looped language models that constructs verified,
    depth-specific reasoning targets based on student rollouts
    and directly supervises multiple recurrent loops.
    To mitigate interference among loop-specific learning objectives,
    \ourmethod further incorporates final-loop-anchored gradient
    alignment, which coordinates learning across recurrent depths
    while preserving the optimization direction of the final-loop
    objective.

    \item We conduct extensive experiments with Ouro-2.6B-Base,
    two teacher models, and five benchmarks spanning mathematical
    reasoning and code generation.
    \ourmethod achieves the highest average performance with both
    teachers, demonstrating the effectiveness of student-aware,
    depth-specific distillation.
\end{itemize}
\section{Related Work}
\label{sec:related_work}

\subsection{Looped Language Models}

Looped, or recurrent-depth, Transformers increase effective computation
by repeatedly applying shared Transformer blocks, providing a
parameter-efficient alternative to scaling model depth
\citep{dehghani2018universal}.
Recent work has revisited this paradigm for modern language models.
Relaxed Recursive Transformers convert pretrained Transformers into
compact recursive models through cross-layer parameter sharing and
loop-specific low-rank adaptation \citep{bae2025relaxed},
while LoopUS recasts pretrained LLMs into recurrent latent
refinement models \citep{park2026loopus}.
Huginn demonstrates the benefits of scaling test-time computation
through recurrent latent reasoning \citep{geiping2026scaling},
while Ouro further scales recurrent pretraining and introduces
learned depth allocation \citep{zhu2025scaling}.
More recently, OrbitLM investigates practical training strategies
for LoopLMs \citep{marchenko2026closing}, and ARLoop improves recurrent
architectures through attention-based residual connections
\citep{yao2026arloop}.
The paradigm has also been extended to specialized applications,
including code generation with LoopCoder \citep{yang2026loopcoder}
and general agentic capabilities with Nanbeige4.2-3B
\citep{lab2026nanbeige4}.

A growing line of work investigates how reasoning supervision interacts
with recurrent computation. RELAY aligns explicit CoT steps with loop
iterations and applies iteration-wise supervision
\citep{yu2026enhancing}, while LOTUS supervises latent representations
using corresponding CoT steps \citep{fan2026bridging}.
Reinforcement learning has also been applied to recurrent models:
RLTT distributes reward across Ouro's latent thought trajectory
\citep{williams2026prioritize}, while Loopie applies sequence-level
reinforcement learning to looped mixture-of-experts models on
mathematical and coding tasks after supervised training
\citep{gao2026looploopies}.
Unlike these approaches, \ourmethod investigates how reasoning
knowledge from a stronger teacher LLM can be transferred to a
pretrained LoopLM through student-aware, depth-specific supervision.

\subsection{Knowledge Distillation for LLM Reasoning}

Knowledge distillation transfers capabilities from a large teacher
to a smaller student.
Sequence-level distillation trains on teacher-generated sequences
\citep{kim2016sequence}, while reasoning distillation extends this
paradigm to teacher-generated chain-of-thought trajectories
\citep{magister2023teaching,ho2023large}.
Recent work improves the effectiveness of such supervision through
token-level selection and reweighting \citep{shen2026training},
or through trajectory-level selection based on informativeness
and alignment with the student's reasoning distribution
\citep{yang2026reasoning}.

Another line of work investigates on-policy distillation (OPD),
which reduces the training--inference mismatch by incorporating
student-generated trajectories into distillation.
MiniLLM employs reverse KL divergence to improve distribution
matching \citep{gu2024minillm}, while Generalized Knowledge
Distillation (GKD) provides token-level teacher supervision on
student-generated prefixes \citep{agarwal2024policy}.
DistiLLM further improves distillation through an adaptive training
objective and the use of student-generated outputs
\citep{ko2024distillm}.
Recent work also extends on-policy distillation to models with
different tokenizers \citep{patiño2025_unlocking_on_policy_distillation_for_any_model_family}.
However, student rollouts may enter erroneous reasoning paths,
limiting the effectiveness of subsequent token-level teacher
supervision.
Trajectory-Refined Distillation (TRD) addresses this limitation
by having the teacher revise student-generated trajectories
before distillation \citep{jiang2026trajectoryrefineddistillation}.

Unlike existing approaches that primarily improve supervision
at the token or trajectory level, \ourmethod introduces recurrent
depth as an additional dimension of reasoning distillation.
By constructing student-aware supervision targets for individual
loops and coordinating their learning objectives, \ourmethod
explicitly accounts for the recurrent computation of LoopLMs.

\section{Proposed Method}
\subsection{Preliminary}

A Looped Language Model (LoopLM) repeatedly applies the same Transformer layers before predicting a token.
Let \(\mathcal{V}\) be the vocabulary, \(d\) the hidden dimension, and \(z_{1:M}\) a sequence of \(M\) tokens.
Denote the token embedding by \(\operatorname{emb}:\mathcal{V}\rightarrow\mathbb{R}^{d}\) and a stack of \(L\) causal Transformer layers by
\[
    \mathcal{M}_{\theta}
    =\mathcal{T}_{\theta_L}\circ\cdots\circ
     \mathcal{T}_{\theta_1},
\]
where \(\theta\)=($\theta_1$, ..., $\theta_L$) denotes the parameters of the L-layer Transformer stack.
Starting from the embedded sequence \(H^{(0)}=\operatorname{emb}(z_{1:M})\), the model computes
\begin{equation}
    H^{(r)}=\mathcal{M}_{\theta}(H^{(r-1)}),
    \qquad r=1,\ldots,R,
    \label{eq:looplm_recurrence}
\end{equation}
where \(R\) is the maximum recurrent depth.
The same parameters \(\theta\) are reused at every loop.
Thus, \(r=1\) corresponds to one pass through the \(L\)-layer stack, whereas \(r>1\) performs additional latent computation with that stack.

Each depth has a next-token prediction through the shared language modeling head.
If \(h_{\ell}^{(r)}\) is the hidden state at position \(\ell\) after \(r\) loops, then
\begin{equation}
    p_{\theta}^{(r)}(\cdot\mid z_{1:\ell})
    =\operatorname{softmax}\!\left(
        \operatorname{lmhead}(h_{\ell}^{(r)})
      \right),
    \label{eq:looplm_readout}
\end{equation}
where \(\operatorname{lmhead}:\mathbb{R}^{d}\rightarrow\mathbb{R}^{|\mathcal{V}|}\).
A next-token loss can therefore be computed at each recurrent depth:
\[
    \mathcal{L}_{\mathrm{LM}}^{(r)}
    =-\sum_{\ell=1}^{M-1}
      \log p_{\theta}^{(r)}(z_{\ell+1}\mid z_{1:\ell}).
\]

\subsection{Overview}
\label{sec:method_overview}

\begin{figure}[t]
    \centering
    \includegraphics[width=\linewidth]{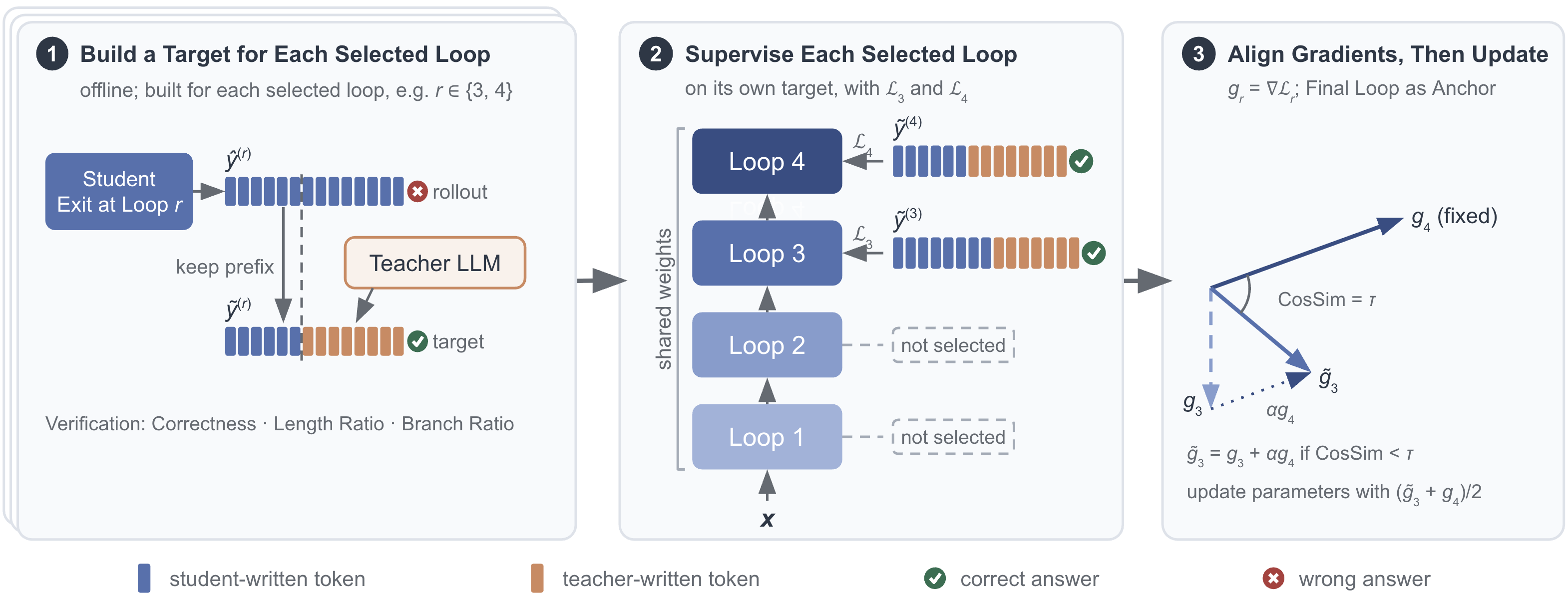}
    \caption{
        Overview of \ourmethod.
        The student generates trajectories at selected recurrent depths.
        The rewrite harness corrects and verifies them using teacher guidance.
        Each accepted target supervises the student readout at the
        corresponding depth.
        Finally, gradients from supervised intermediate loops are aligned
        with the final-loop gradient to mitigate interference across
        recurrent depths.
    }
    \label{fig:main}
\end{figure}

\ourmethod follows three stages, illustrated in \Cref{fig:main}.
Let $\mathcal{R}\subseteq\{1,\ldots,R\}$ denote a selected subset
of recurrent depths for supervision, including the final depth $R$.
For each training problem $x$ and selected depth $r\in\mathcal{R}$,
we generate a student rollout $\hat{y}^{(r)}$ by fixing
the student's readout to depth $r$.
The rewrite harness uses the teacher's original solution $y^T$
and the student rollout $\hat{y}^{(r)}$ to construct a verified,
student-compatible trajectory $\tilde{y}^{(r)}$.
Each accepted rewrite then supervises the student readout
at its corresponding recurrent depth.
Finally, to mitigate gradient interference across supervised
depths, we align the gradients from selected intermediate loops
with the final-loop gradient before updating the shared
student parameters.

\subsection{Depth-Specific Student-Aware Trajectory Rewriting}
\label{sec:trajectory_rewriting}

\paragraph{Depth-specific student rollouts.}
For each problem $x$ and selected recurrent depth
$r\in\mathcal{R}$, we generate a raw student rollout
$\hat{y}^{(r)}$ by fixing the exit depth to $r$ for every
generated token:
\begin{equation}
    \hat{y}^{(r)}
    \sim P_{\theta}^{(r)}(\cdot\mid x),
    \qquad r\in\mathcal{R},
    \label{eq:student_rollout}
\end{equation}
where $P_{\theta}^{(r)}$ is the autoregressive distribution
over complete trajectories induced by the depth-$r$ next-token
distribution $p_{\theta}^{(r)}$ defined in
\Cref{eq:looplm_readout}.
The collection $\{\hat{y}^{(r)}\}_{r\in\mathcal{R}}$
captures the student's reasoning behavior at the selected
recurrent depths, including differences in length,
organization, exploration, and self-correction.
Let $y^T$ denote the teacher's original reasoning trajectory
for $x$.
For each selected depth, we use $y^T$ as a solution reference
and $\hat{y}^{(r)}$ as a student behavioral reference
to construct a student-adapted reasoning trajectory.

\paragraph{Trajectory adaptation.}
To construct supervision targets compatible with the student's
reasoning behavior, we adopt a prefix-continuation strategy.
The intuition is to preserve the student's initial reasoning
structure while allowing the teacher to correct erroneous
reasoning and regenerate potentially unproductive suffixes.
Given a raw student rollout $\hat{y}^{(r)}$ at a selected
recurrent depth $r\in\mathcal{R}$, we retain a prefix of length
\begin{equation}
    k_r = \left\lfloor \rho |\hat{y}^{(r)}| \right\rfloor,
\end{equation}
where $|\hat{y}^{(r)}|$ denotes the number of student tokens
and $\rho\in[0,1]$ is a hyperparameter controlling the
proportion of the student trajectory retained.
The teacher receives the problem $x$, its original solution
$y^T$, and the student prefix $\hat{y}^{(r)}_{1:k_r}$,
and generates a continuation that completes the reasoning
trajectory.
If the prefix contains incorrect reasoning, the teacher is
instructed to explicitly correct it in the continuation.
Denoting the teacher adaptation operation by $\mathcal{R}_T$,
the resulting candidate trajectory is given by
\begin{equation}
    \bar{y}^{(r)}
    =
    \hat{y}^{(r)}_{1:k_r}
    \mathbin{\Vert}
    \mathcal{R}_T
    \bigl(x,y^T,\hat{y}^{(r)}_{1:k_r}\bigr),
    \label{eq:adaptive_rewrite}
\end{equation}
where $\Vert$ denotes sequence concatenation.
The prefix ratio $\rho$ controls the trade-off between
preserving the student's original reasoning and allowing
the teacher to revise it.
In particular, setting $\rho=0$ corresponds to regenerating
the entire trajectory without retaining a student prefix.
Candidate trajectories are evaluated by the verification
harness described in \Cref{sec:rewrite_verification}.
An accepted trajectory, denoted by $\tilde{y}^{(r)}$, serves
as the supervision target for the student readout at
the corresponding recurrent depth $r$.
The prompts used for trajectory adaptation are provided
in \Cref{app:prompts}.

\subsection{Trajectory Verification}
\label{sec:rewrite_verification}

We verify each candidate trajectory based on both solution
quality and compatibility with the student's reasoning behavior
at the corresponding recurrent depth.

\paragraph{Reasoning profiles.}
To characterize the student's reasoning structure, we analyze
each raw student rollout $\hat{y}^{(r)}$ using
LCoT2Tree~\citep{jiang-etal-2025-makes}, which decomposes a
trajectory into thought units, labels their reasoning roles,
and organizes them into a reasoning tree:
\begin{equation}
    \bigl(\mathcal{S}^{(r)},\mathcal{G}^{(r)}\bigr)
    = \operatorname{LCoT2Tree}\bigl(\hat{y}^{(r)}\bigr),
    \qquad
    \mathcal{S}^{(r)}
    = \bigl\{(s_i^{(r)},a_i^{(r)})\bigr\}_{i=1}^{m_r},
    \label{eq:reasoning_segments}
\end{equation}
where $\mathcal{G}^{(r)}$ is the reasoning tree,
$\mathcal{S}^{(r)}$ is the collection of labeled thought units,
$s_i^{(r)}$ denotes a thought unit, and $a_i^{(r)}$ denotes
its reasoning role, such as continuous logic, exploration,
backtracking, or verification.
We summarize the rollout by a reasoning profile
$\psi^{(r)}=(\ell^{(r)},b^{(r)},M^{(r)})$, where
$\ell^{(r)}=|\hat{y}^{(r)}|$ is the token length,
$b^{(r)}$ is the number of exploratory branches in
$\mathcal{G}^{(r)}$, and $M^{(r)}$ contains characteristic
discourse markers.
We apply the same procedure to the candidate trajectory
$\bar{y}^{(r)}$ to obtain its reasoning profile
$\bar{\psi}^{(r)}=(\bar{\ell}^{(r)},\bar{b}^{(r)},\bar{M}^{(r)})$.

\paragraph{Solution quality.}
A task-specific verifier checks the final answer or executable
output.
We additionally require the candidate to be complete and free
of unresolved reasoning errors and degenerate repetition.
Incorrect exploratory attempts may be retained if their errors
are subsequently identified and corrected.

\paragraph{Student compatibility.}
An unconstrained teacher continuation may compress the student's
exploratory reasoning into a substantially shorter and more
direct solution.
To reduce such supervision mismatch, we require
\begin{equation}
    \tau_{\mathrm{len}}^{-}
    \leq
    \frac{\bar{\ell}^{(r)}}{\ell^{(r)}}
    \leq
    \tau_{\mathrm{len}}^{+},
    \qquad
    \tau_{\mathrm{branch}}^{-}
    \leq
    \frac{\bar{b}^{(r)}}{b^{(r)}}
    \leq
    \tau_{\mathrm{branch}}^{+},
    \label{eq:rewrite_acceptance}
\end{equation}
where the thresholds are hyperparameters and the branch-ratio
constraint applies only when $b^{(r)}>0$.
These constraints encourage the candidate to preserve the
length and extent of exploration of the student rollout.
We additionally check that exploratory branches correspond
to recognizable student attempts and encourage the preservation
of characteristic discourse markers.

A candidate satisfying both criteria is accepted as
$\tilde{y}^{(r)}$.
Otherwise, the harness returns rejection reasons to the teacher
for revision.
If no candidate passes verification within the allowed attempts,
we use a verified teacher trajectory as fallback.
Detailed hyperparameter settings, trajectory statistics, and
training-data coverage are provided in \Cref{app:data_construction}.

\subsection{Multi-Loop Supervision}
\label{sec:multi_loop_supervision}

A looped language model provides a next-token distribution
$p_{\theta}^{(r)}$ after each recurrent depth $r$.
In \ourmethod, we supervise selected recurrent depths
$\mathcal{R}\subseteq\{1,\ldots,R\}$, including the final
depth $R$, using distinct reasoning targets adapted to
the student's behavior at the corresponding depths.

\paragraph{Depth-specific supervision.}
For each problem $x$ and selected depth $r\in\mathcal{R}$,
we teacher-force the adapted trajectory $\tilde{y}^{(r)}$
and evaluate its next-token loss at depth $r$.
The depth-specific distillation objective is defined as
\begin{equation}
    \mathcal{L}_{\mathrm{LoopDistill}}^{(r)}(\theta)
    =
    -\mathbb{E}_{x\sim\mathcal{D}}
    \left[
        \frac{1}{\tilde{\ell}^{(r)}}
        \sum_{t=1}^{\tilde{\ell}^{(r)}}
        \log p_{\theta}^{(r)}
        \!\left(
            \tilde{y}^{(r)}_t
            \mid x,\tilde{y}^{(r)}_{<t}
        \right)
    \right],
    \label{eq:multi_loop_loss}
\end{equation}
where $\mathcal{D}$ denotes the training dataset and
$\tilde{\ell}^{(r)}=|\tilde{y}^{(r)}|$.
Unlike supervising different depths with a shared target,
this objective provides direct supervision tailored to
the reasoning behavior of each selected readout.

\paragraph{Final-loop-anchored gradient alignment.}
Although depth-specific supervision provides complementary
learning signals, the corresponding objectives share model
parameters and may induce conflicting optimization directions.
Moreover, the supervised depths play asymmetric roles:
the final-loop readout provides the primary prediction,
while intermediate-loop readouts provide auxiliary supervision.
We therefore introduce final-loop-anchored gradient alignment,
which selectively adjusts intermediate-loop gradients with
respect to the final-loop gradient.

Let
\begin{equation}
    \mathbf{g}_r =
    \nabla_{\theta}
    \mathcal{L}_{\mathrm{LoopDistill}}^{(r)}(\theta)
\end{equation}
denote the gradient of the distillation objective at depth $r$.
We designate $\mathbf{g}_R$ as the anchor and measure
the cosine similarity of each supervised intermediate-loop gradient
with the anchor:
\begin{equation}
    c_r =
    \frac{
        \langle \mathbf{g}_r,\mathbf{g}_R\rangle
    }{
        \|\mathbf{g}_r\|\|\mathbf{g}_R\|
    }.
    \label{eq:loop_grad_cosine}
\end{equation}
For each $r\in\mathcal{R}\setminus\{R\}$, we introduce
an alignment target $\tau_r\in(-1,1)$ as a hyperparameter.
An intermediate-loop gradient is adjusted only when its
cosine similarity with the anchor falls below this target:
\begin{equation}
    \tilde{\mathbf{g}}_r =
    \begin{cases}
        \mathbf{g}_r+\alpha_r\mathbf{g}_R,
            & c_r < \tau_r,\\
        \mathbf{g}_r,
            & c_r \geq \tau_r.
    \end{cases}
    \label{eq:loop_grad_alignment}
\end{equation}
Following the cosine-based gradient adjustment of
\citet{wang2020gradient}, for nonzero, noncollinear
gradients, we set
\begin{equation}
    \alpha_r =
    \frac{\|\mathbf{g}_r\|}{\|\mathbf{g}_R\|}
    \left(
        \frac{\tau_r\sqrt{1-c_r^2}}
        {\sqrt{1-\tau_r^2}}
        -c_r
    \right),
    \label{eq:loop_grad_coefficient}
\end{equation}
which achieves the target cosine similarity while preserving
the component of $\mathbf{g}_r$ orthogonal to $\mathbf{g}_R$.
The final-loop gradient remains unchanged,
i.e., $\tilde{\mathbf{g}}_R=\mathbf{g}_R$.

After gradient alignment, we aggregate the resulting gradients
across the selected recurrent depths:
\begin{equation}
    \mathbf{g}_{\mathrm{LoopDistill}}
    =
    \frac{
        \sum_{r\in\mathcal{R}}
        \lambda_r\tilde{\mathbf{g}}_r
    }{
        \sum_{r\in\mathcal{R}}\lambda_r
    },
    \label{eq:loopdistill_gradient}
\end{equation}
where $\lambda_r>0$ controls the relative contribution
of supervision at depth $r$.
In the absence of gradient alignment, this aggregation
is equivalent to optimizing a weighted average of the
depth-specific distillation losses.
Unless otherwise specified, we assign equal weights
to all supervised depths.
In practice, gradients are estimated using minibatches,
and alignment is applied before each parameter update.
When gradient adjustment is undefined due to zero-norm
or collinear gradients, we retain the corresponding
unmodified gradients.
This asymmetric design mitigates potential interference
from intermediate-loop supervision while preserving the
original final-loop learning signal.

\section{Experiments}
\label{sec:experiments}

We evaluate \ourmethod on mathematical reasoning and code
generation benchmarks, using Ouro-2.6B-Base as the looped student.
We distill from two non-looped teachers, Qwen3-30B-A3B and
gpt-oss-20B, to assess the effectiveness of \ourmethod across
different teacher reasoning patterns.
Our experiments address three questions:
(1) Does \ourmethod improve the mathematical reasoning and code
generation capabilities of a looped student?
(2) Does student-aware, depth-specific trajectory adaptation
provide more effective supervision than direct distillation
of teacher-generated trajectories?

\subsection{Experimental Setup}
\label{sec:exp_setup}

\paragraph{Student and teacher models.}
We use Ouro-2.6B-Base~\citep{zhu2025scaling} as the student in the main experiments. For each training problem, we generate student
trajectories at fixed recurrent depths and construct teacher rewrites
using the verification harness in
\Cref{sec:trajectory_rewriting,sec:rewrite_verification}. Accepted
rewrites supervise their corresponding loops as described in
\Cref{sec:multi_loop_supervision}. We repeat this procedure separately
with Qwen3-30B-A3B~\citep{yang2025qwen3technicalreport} and
gpt-oss-20b~\citep{openai2025gptoss120bgptoss20bmodel} as teachers.

\paragraph{Datasets and benchmarks.}
For mathematical reasoning, we use DAPO-Math-8k-Stratified,
an 8,000-problem subset of DAPO-Math
\citep{yu2025dapoopensourcellmreinforcement},
with 7,500 problems for training and 500 for validation.
We consider four mathematical reasoning benchmarks:
AIME24, AIME25, AIME26, and the English, text-only
competition mathematics subset of OlympiadBench
(\texttt{OE\_TO\_maths\_en\_COMP})
\citep{he-etal-2024-olympiadbench}.
For code generation, we use KoDCode-Light-RL-10k
\citep{xu2025kodcode}, containing 10,000 programming
problems for training, and LiveCodeBench v5
\citep{jain2025livecodebench}, comprising 880 programming
problems, for evaluation.

\paragraph{Training setup.}
We perform full-parameter fine-tuning for $3$ epochs
with a peak learning rate of $2\times10^{-5}$, a cosine
learning rate schedule, and a warmup ratio of $0.1$.
Unless otherwise specified, we supervise loops 3 and 4
of the student model with equal weights.
We use a micro-batch size of $1$ and $128$ gradient
accumulation steps, with a maximum sequence length of
$16{,}384$ tokens and dynamic padding.

\paragraph{Evaluation setup.}
We evaluate the student using its final-loop readout (loop 4),
with a temperature of $0.6$, top-$p$ of $0.95$, and
top-$k$ of $0$.
For mathematical reasoning, we use a maximum generation
budget of $16{,}384$ tokens and a prompt budget of $1{,}024$
tokens, and report answer accuracy using the answer extraction
and grading procedure of each benchmark.
For code generation, we report pass@1 on LiveCodeBench v5
with a maximum generation budget of $32{,}768$ tokens.
For both mathematical reasoning and code generation, we conduct
three independent evaluation runs and report the average
performance across the three runs.
All training and evaluation experiments are conducted
on a single node with eight NVIDIA H200 GPUs.

\paragraph{Baselines.}
We compare \ourmethod with \rebuttal{seven} distillation baselines.
\textbf{KD}~\citep{kim2016sequence} trains the student by teacher-forced cross-entropy on complete teacher-generated reasoning trajectories.
\rebuttal{
\textbf{RSR}~\citep{yang2026reasoningtrajectoriesteachstudents} selects teacher-generated reasoning trajectories using the Rank-Surprisal Ratio, which measures their informativeness and alignment with the student.
}
\textbf{TRD}~\citep{jiang2026trajectoryrefineddistillation} asks the teacher to refine a student rollout, then applies token-level distillation along the refined trajectory.
TRD provides a particularly relevant comparison for trajectory rewriting; our method additionally constructs and verifies loop-specific targets for selected recurrent depths and coordinates their supervision through final-loop-anchored gradient alignment.
\rebuttal{
\textbf{SE-KD}~\citep{tavor2026rethinking} selectively distills tokens with high student predictive entropy, focusing supervision on uncertain positions.
}
\rebuttal{
\textbf{AdaKD}~\citep{xie2026llm} dynamically adjusts token-level distillation through adaptive token selection and temperature scaling.
}
\textbf{OPD}~\citep{agarwal2024onpolicydistillationlanguagemodels} samples student trajectories and uses teacher feedback at the sampled prefixes.
\rebuttal{
\textbf{FiRe-OPD}~\citep{li2026filter} extends on-policy distillation by filtering low-quality student trajectories and reweighting informative tokens within the retained trajectories.
}
The original formulations of TRD, SE-KD, AdaKD, OPD, and FiRe-OPD assume that the teacher and student share the same tokenizer for token-level distillation.
Since our teacher and student models use different tokenizers, we adopt Hugging Face's GOLD implementation to enable cross-tokenizer distillation for these methods while retaining their respective distillation strategies.
These baselines are marked with $^{*}$ in \Cref{tab:main_results}.

\begin{table}[t]
\centering
\caption{
Main results with Ouro-2.6B-Base as the student and
Qwen3-30B-A3B or gpt-oss-20B as the teacher.
Models are trained on DAPO-Math-8k-Stratified for
mathematical reasoning
\rebuttal{and KoDCode-Light-RL-10k for code generation}.
We report mathematical reasoning accuracy (\%)
\rebuttal{and LiveCodeBench v5 pass@1 (\%)}.
Average denotes the arithmetic mean across all benchmarks.
The best and second-best results for each teacher
are \textbf{bolded} and \underline{underlined}, respectively.
$^{*}$ denotes methods adapted for cross-tokenizer
distillation using Hugging Face's GOLD implementation.
}
\label{tab:main_results}
\small
\begin{adjustbox}{max width=\linewidth}
\begin{tabular}{lcccccc}
\toprule
Method & AIME24 & AIME25 & AIME26 & OlympiadBench
& \rebuttal{LiveCodeBench v5} & Average \\
\midrule

\multicolumn{7}{l}{\textbf{Student: Ouro-2.6B-Base}} \\
\midrule
No Distillation & 40.0 & 33.3 & 38.9 & 59.2
& \rebuttal{40.0} & 42.3 \\

\midrule
\multicolumn{7}{l}{\textbf{Teacher: Qwen3-30B-A3B}} \\
\midrule
KD & 36.7 & 34.4 & 38.9 & 61.1
& \rebuttal{68.5} & 47.9 \\
\rebuttal{RSR}
& \rebuttal{36.7} & \rebuttal{36.7}
& \rebuttal{36.7} & \rebuttal{57.6}
& \rebuttal{\underline{69.2}} & \rebuttal{47.4} \\
TRD$^{*}$ & 46.7 & 36.7 & 40.0 & 59.7
& \rebuttal{68.3} & \underline{50.3} \\
\rebuttal{SE-KD$^{*}$}
& \rebuttal{32.2} & \rebuttal{33.3}
& \rebuttal{28.9} & \rebuttal{57.4}
& \rebuttal{68.6} & \rebuttal{44.1} \\
\rebuttal{AdaKD$^{*}$}
& \rebuttal{33.3} & \rebuttal{33.3}
& \rebuttal{35.6} & \rebuttal{57.1}
& \rebuttal{68.3} & \rebuttal{45.5} \\
OPD$^{*}$ & 48.9 & 41.1 & 32.2 & 56.4
& \rebuttal{19.4} & 39.6 \\
\rebuttal{FiRe-OPD$^{*}$}
& \rebuttal{\underline{51.1}}
& \rebuttal{\underline{43.3}}
& \rebuttal{\underline{45.6}}
& \rebuttal{\underline{64.7}}
& \rebuttal{14.0} & \rebuttal{43.7} \\
\textbf{LoopDistill (Ours)}
& \textbf{60.0} & \textbf{56.7}
& \textbf{60.0} & \textbf{67.0}
& \rebuttal{\textbf{71.5}} & \textbf{63.0} \\

\midrule
\multicolumn{7}{l}{\textbf{Teacher: gpt-oss-20B}} \\
\midrule
KD & 20.0 & 23.3 & 25.6 & 48.9
& \rebuttal{35.3} & 30.6 \\
\rebuttal{RSR}
& \rebuttal{\underline{34.4}}
& \rebuttal{27.8}
& \rebuttal{34.4} & \rebuttal{55.0}
& \rebuttal{49.2} & \rebuttal{40.2} \\
TRD$^{*}$ & 32.2 & \textbf{35.6} & 35.6
& \underline{57.6}
& \rebuttal{47.5} & 41.7 \\
\rebuttal{SE-KD$^{*}$}
& \rebuttal{20.0} & \rebuttal{21.1}
& \rebuttal{20.0} & \rebuttal{45.4}
& \rebuttal{38.6} & \rebuttal{29.0} \\
\rebuttal{AdaKD$^{*}$}
& \rebuttal{\underline{34.4}}
& \rebuttal{28.9}
& \rebuttal{\textbf{45.6}} & \rebuttal{53.8}
& \rebuttal{\underline{50.0}}
& \rebuttal{\underline{42.5}} \\
OPD$^{*}$ & 12.2 & 20.0 & 16.7 & 37.3
& \rebuttal{24.9} & 22.2 \\
\rebuttal{FiRe-OPD$^{*}$}
& \rebuttal{14.4} & \rebuttal{14.4}
& \rebuttal{13.3} & \rebuttal{38.4}
& \rebuttal{10.9} & \rebuttal{18.3} \\
\textbf{LoopDistill (Ours)}
& \textbf{42.2} & \underline{33.3}
& \underline{40.0} & \textbf{60.2}
& \rebuttal{\textbf{54.2}} & \textbf{46.0} \\
\bottomrule
\end{tabular}
\end{adjustbox}
\end{table}

\subsection{Main Results}
\label{sec:main_results}

\paragraph{Teacher trajectories can produce negative transfer.}
\Cref{tab:main_results} shows that the effectiveness of direct KD depends strongly on the teacher.
With Qwen3-30B-A3B, KD improves the average performance of the unadapted Ouro-2.6B-Base from 42.3\% to 47.9\%, but reduces AIME24 accuracy from 40.0\% to 36.7\%.
With gpt-oss-20B, KD falls below the unadapted student on all five benchmarks, reducing the average performance from 42.3\% to 30.6\%.
These results demonstrate that reasoning trajectories from a substantially larger teacher do not necessarily provide suitable supervision for a looped student, motivating distillation strategies that account for the student's reasoning behavior.

\paragraph{Student-aware supervision improves knowledge transfer.}
\ourmethod consistently improves over the unadapted student and direct KD across all five benchmarks with both teachers.
In particular, with gpt-oss-20B, \ourmethod reverses the negative transfer observed with direct KD, improving the average performance from 30.6\% to 46.0\%.
With Qwen3-30B-A3B, \ourmethod achieves an average performance of 63.0\%, substantially improving upon both the unadapted student and direct KD.
These results highlight the effectiveness of adapting teacher supervision to the reasoning behavior of individual recurrent depths.

\paragraph{Comparison with advanced distillation methods.}
\ourmethod achieves the highest average score with both teachers.
With Qwen3-30B-A3B, its average of 63.0\% exceeds the strongest baseline, TRD (50.3\%), by 12.7 percentage points, and it ranks first on all five benchmarks, with the largest margin of 14.4 points on AIME26.
TRD is the closest baseline: it also refines student rollouts, but it does not construct loop-specific targets.
\ourmethod outperforms it on every benchmark under this teacher, which suggests a benefit from extending trajectory refinement to depth-specific supervision in LoopLMs.
With gpt-oss-20B, its average of 46.0\% exceeds the strongest baseline, AdaKD (42.5\%), by 3.5 points.
Although TRD is higher on AIME25 and AdaKD is higher on AIME26, \ourmethod achieves the best results on the remaining three benchmarks: AIME24, OlympiadBench, and LiveCodeBench v5.
Overall, \ourmethod achieves the best mathematical-reasoning average and the best code-generation score with both teachers, supporting student-aware, multi-loop distillation in both domains.

\subsection{\rebuttal{Computational Cost and Efficiency}}
\label{sec:computational_cost}

\rebuttal{
We analyze the computational cost of \ourmethod
using Qwen3-30B-A3B as the teacher and Ouro-2.6B-Base
as the student, with detailed token consumption and
GPU-hour measurements provided in
Appendix~\ref{app:computational_cost}.
Although \ourmethod introduces additional overhead from
student rollouts, teacher rewriting, and verification,
these operations are performed only once during offline
data preparation.
Compared with OPD, \ourmethod achieves stronger
performance while using 47.6\% fewer GPU hours
(82.7 vs.\ 157.8).
Furthermore, simply increasing the computational budget
of conventional KD does not yield comparable gains:
KD with three teacher-generated trajectories per problem
consumes more generated tokens than \ourmethod
(214.2M vs.\ 194.8M), yet achieves substantially lower
average AIME accuracy (38.9\% vs.\ 58.9\%).
Specifically, \ourmethod improves average AIME accuracy
by 20.0 percentage points while consuming 9.1\% fewer
generated tokens.
These results suggest that the improvements of
\ourmethod arise from more effective distillation
rather than increased computation alone.
}

\subsection{Ablation Study}
\label{sec:ablation}

\paragraph{Rewriting improves the training target.}
As shown in \Cref{tab:ablation_results}, holding final-loop
supervision fixed, replacing the original teacher trajectories
with verified, student-aware rewrites improves accuracy on all
four benchmarks with both teachers.
The improvement is particularly pronounced for gpt-oss-20B,
with AIME24 accuracy increasing from 20.0\% to 42.2\%.
These results demonstrate that student-aware rewrites can
provide more effective supervision than original teacher
trajectories.

\paragraph{Intermediate-loop supervision depends on the target.}
Applying two-loop supervision to the original teacher
trajectories yields mixed results (\Cref{tab:ablation_results}).
In contrast, combining depth-specific rewrites with two-loop
supervision and gradient alignment improves performance on all
four benchmarks with Qwen3-30B-A3B and three benchmarks with
gpt-oss-20B, while maintaining accuracy on AIME24.
These results highlight the importance of both depth-specific
target construction and coordinated supervision across
recurrent depths.

\paragraph{Effect of supervised recurrent depths.}
We investigate different combinations of supervised recurrent
depths using Qwen3-30B-A3B as the teacher.
As shown in \Cref{tab:loop_selection} in
Appendix~\ref{app:supervised_depths}, supervising loops 3 and 4
achieves the highest accuracy across all four benchmarks,
while supervising all four loops reduces average AIME
accuracy from 58.9\% to 46.3\%.
These results suggest that supervising more recurrent depths
does not necessarily improve distillation, highlighting the
importance of selecting appropriate supervision depths.

\begin{table*}[t]
\centering
\caption{
Ablation study with Ouro-2.6B-Base as the student and
Qwen3-30B-A3B and gpt-oss-20B as teachers.
All models are distilled using DAPO-Math-8k-Stratified.
We report mathematical reasoning accuracy (\%).
}
\label{tab:ablation_results}
\small
\setlength{\tabcolsep}{7pt}
\begin{tabular}{llcccc}
\toprule
& & \multicolumn{4}{c}{\textbf{Mathematical reasoning}} \\
\cmidrule(lr){3-6}
\textbf{Trajectory} & \textbf{Supervision} &
\textbf{AIME24} &
\textbf{AIME25} &
\textbf{AIME26} &
\textbf{OlympiadBench} \\
\midrule

\multicolumn{6}{l}{\textit{Teacher: Qwen3-30B-A3B}} \\
Teacher & Last-loop
& 36.7 & 34.4 & 38.9 & 61.1 \\

Teacher & Two-loop
& 44.4 & 34.4 & 41.1 & 59.5 \\

Rewritten Student & Last-loop
& 40.0 & 41.1 & 45.6 & 66.3 \\

Rewritten Student & Two-loop
& \textbf{60.0} & \textbf{56.7} & \textbf{60.0} & \textbf{67.0} \\

\midrule

\multicolumn{6}{l}{\textit{Teacher: gpt-oss-20B}} \\
Teacher & Last-loop
& 20.0 & 23.3 & 25.6 & 48.9 \\

Teacher & Two-loop
& 28.9 & 23.3 & 27.8 & 51.1 \\

Rewritten Student & Last-loop
& \textbf{42.2} & 30.0 & 33.3 & 57.2 \\

Rewritten Student & Two-loop
& \textbf{42.2} & \textbf{33.3} & \textbf{40.0} & \textbf{60.2} \\

\bottomrule
\end{tabular}
\end{table*}

\paragraph{Necessity of depth-specific targets.}
We compare \ourmethod with two variants:
\textit{Shared}, which uses loop-4 rewrites to supervise
both loops, and \textit{Swap}, which exchanges the
rewrites assigned to loops 3 and 4.
As shown in \Cref{tab:shared_swap_qwen} and \Cref{tab:shared_swap_oss} in
Appendix~\ref{app:additional_ablations}, \ourmethod achieves
the highest average AIME accuracy with both teachers,
highlighting the benefit of matching supervision targets
to their corresponding recurrent depths.
Moreover, increasing target diversity in conventional KD
by sampling three teacher trajectories per problem does not
yield comparable gains, despite using more generated tokens
(see \Cref{tab:diversity_qwen} and \Cref{tab:diversity_oss} in
Appendix~\ref{app:additional_ablations}).
These results suggest that the improvements of \ourmethod
cannot be attributed solely to increased target diversity.

\paragraph{Intermediate-loop performance.}
As shown in \Cref{tab:intermediate_loop_results} in
Appendix~\ref{app:additional_ablations}, with Qwen3-30B-A3B
as the teacher, \ourmethod improves loop-3 average AIME
accuracy from 35.9\% to 44.1\% over conventional KD,
with improvements across all four benchmarks.
These results demonstrate that depth-specific supervision
benefits both final-loop and intermediate-loop reasoning.
\section{Conclusion}

We introduced \ourmethod, a student-aware distillation framework
for looped language models that combines depth-specific trajectory
adaptation, multi-loop supervision, and final-loop-anchored
gradient alignment.
Experiments on mathematical reasoning and code generation
show that \ourmethod achieves the highest average performance
with both teachers.
These results highlight the importance of adapting supervision
targets and optimization strategies to the recurrent architecture
of LoopLMs.
Future work could explore adaptive selection of supervised
recurrent depths and extend student-aware distillation to
a broader range of recurrent architectures and reasoning tasks.

\clearpage
\bibliography{iclr2027_conference}

@inproceedings{saunshi2025reasoning,
  title={Reasoning with latent thoughts: On the power of looped transformers},
  author={Saunshi, Nikunj and Dikkala, Nishanth and Li, Zhiyuan and Kumar, Sanjiv and J Reddi, Sashank},
  booktitle={International Conference on Learning Representations},
  volume={2025},
  pages={14855--14881},
  year={2025}
}

@article{zhu2025scaling,
  title={Scaling latent reasoning via looped language models},
  author={Zhu, Rui-Jie and Wang, Zixuan and Hua, Kai and Zhang, Tianyu and Li, Ziniu and Que, Haoran and Wei, Boyi and Wen, Zixin and Yin, Fan and Xing, He and others},
  journal={arXiv preprint arXiv:2510.25741},
  year={2025}
}

@inproceedings{magister2023teaching,
  title={Teaching small language models to reason},
  author={Magister, Lucie Charlotte and Mallinson, Jonathan and Adamek, Jakub and Malmi, Eric and Severyn, Aliaksei},
  booktitle={Proceedings of the 61st Annual Meeting of the Association for Computational Linguistics (Volume 2: Short Papers)},
  pages={1773--1781},
  year={2023}
}

@inproceedings{shridhar2023distilling,
  title={Distilling reasoning capabilities into smaller language models},
  author={Shridhar, Kumar and Stolfo, Alessandro and Sachan, Mrinmaya},
  booktitle={Findings of the Association for Computational Linguistics: ACL 2023},
  pages={7059--7073},
  year={2023}
}

@inproceedings{bae2025relaxed,
  title={Relaxed recursive transformers: Effective parameter sharing with layer-wise lora},
  author={Bae, Sangmin and Fisch, Adam and Harutyunyan, Hrayr and Ji, Ziwei and Kim, Seungyeon and Schuster, Tal},
  booktitle={International Conference on Learning Representations},
  volume={2025},
  pages={34282--34327},
  year={2025}
}

@inproceedings{yu2026enhancing,
  title={Enhancing auto-regressive chain-of-thought through loop-aligned reasoning},
  author={Yu, Qifan and He, Zhenyu and Li, Sijie and Xun, Zhou and Zhang, Jun and Xu, Jingjing and He, Di},
  booktitle={Proceedings of the 19th Conference of the European Chapter of the Association for Computational Linguistics (Volume 1: Long Papers)},
  pages={2206--2222},
  year={2026}
}

@article{fan2026bridging,
  title={Bridging the Gap Between Latent and Explicit Reasoning with Looped Transformers},
  author={Fan, Ying and Svete, Anej and Lee, Kangwook},
  journal={arXiv preprint arXiv:2606.31779},
  year={2026}
}

@article{williams2026prioritize,
  title={Prioritize the process, not just the outcome: Rewarding latent thought trajectories improves reasoning in looped language models},
  author={Williams, Jonathan and Tureci, Esin},
  journal={arXiv preprint arXiv:2602.10520},
  year={2026}
}

@inproceedings{kim2016sequence,
  title={Sequence-level knowledge distillation},
  author={Kim, Yoon and Rush, Alexander M},
  booktitle={Proceedings of the 2016 conference on empirical methods in natural language processing},
  pages={1317--1327},
  year={2016}
}

@inproceedings{gu2024minillm,
  title={Minillm: Knowledge distillation of large language models},
  author={Gu, Yuxian and Dong, Li and Wei, Furu and Huang, Minlie},
  booktitle={International Conference on Learning Representations},
  volume={2024},
  pages={32694--32717},
  year={2024}
}

@inproceedings{agarwal2024policy,
  title={On-policy distillation of language models: Learning from self-generated mistakes},
  author={Agarwal, Rishabh and Vieillard, Nino and Zhou, Yongchao and Stanczyk, Piotr and Ramos Garea, Sabela and Geist, Matthieu and Bachem, Olivier},
  booktitle={International Conference on Learning Representations},
  volume={2024},
  pages={21246--21263},
  year={2024}
}

@article{ko2024distillm,
  title={Distillm: Towards streamlined distillation for large language models},
  author={Ko, Jongwoo and Kim, Sungnyun and Chen, Tianyi and Yun, Se-Young},
  journal={arXiv preprint arXiv:2402.03898},
  year={2024}
}

@misc{yang2026loopcoderv2loopefficienttesttime,
      title={LoopCoder-v2: Only Loop Once for Efficient Test-Time Computation Scaling}, 
      author={Jian Yang and Shawn Guo and Wei Zhang and Tianyu Zheng and Yaxin Du and Haau-Sing Li and Jiajun Wu and Yue Song and Yan Xing and Qingsong Cai and Zelong Huang and Chuan Hao and Ran Tao and Xianglong Liu and Wayne Xin Zhao and Mingjie Tang and Weifeng Lv and Ming Zhou and Bryan Dai},
      year={2026},
      eprint={2606.18023},
      archivePrefix={arXiv},
      primaryClass={cs.LG},
      url={https://arxiv.org/abs/2606.18023}, 
}

@inproceedings{jiang-etal-2025-makes,
    title = "What Makes a Good Reasoning Chain? Uncovering Structural Patterns in Long Chain-of-Thought Reasoning",
    author = "Jiang, Gangwei  and
      Liu, Yahui  and
      Li, Zhaoyi  and
      Bi, Wei  and
      Zhang, Fuzheng  and
      Song, Linqi  and
      Wei, Ying  and
      Lian, Defu",
    editor = "Christodoulopoulos, Christos  and
      Chakraborty, Tanmoy  and
      Rose, Carolyn  and
      Peng, Violet",
    booktitle = "Proceedings of the 2025 Conference on Empirical Methods in Natural Language Processing",
    month = nov,
    year = "2025",
    address = "Suzhou, China",
    publisher = "Association for Computational Linguistics",
    url = "https://aclanthology.org/2025.emnlp-main.329/",
    doi = "10.18653/v1/2025.emnlp-main.329",
    pages = "6490--6514",
    ISBN = "979-8-89176-332-6"
}

@misc{agarwal2024onpolicydistillationlanguagemodels,
      title={On-Policy Distillation of Language Models: Learning from Self-Generated Mistakes}, 
      author={Rishabh Agarwal and Nino Vieillard and Yongchao Zhou and Piotr Stanczyk and Sabela Ramos and Matthieu Geist and Olivier Bachem},
      year={2024},
      eprint={2306.13649},
      archivePrefix={arXiv},
      primaryClass={cs.LG},
      url={https://arxiv.org/abs/2306.13649}, 
}

@misc{li2025smallmodelsstrugglelearn,
      title={Small Models Struggle to Learn from Strong Reasoners}, 
      author={Yuetai Li and Xiang Yue and Zhangchen Xu and Fengqing Jiang and Luyao Niu and Bill Yuchen Lin and Bhaskar Ramasubramanian and Radha Poovendran},
      year={2025},
      eprint={2502.12143},
      archivePrefix={arXiv},
      primaryClass={cs.AI},
      url={https://arxiv.org/abs/2502.12143}, 
}

@misc{yang2026reasoningtrajectoriesteachstudents,
      title={Which Reasoning Trajectories Teach Students to Reason Better? A Simple Metric of Informative Alignment}, 
      author={Yuming Yang and Mingyoung Lai and Wanxu Zhao and Xiaoran Fan and Zhiheng Xi and Mingqi Wu and Chiyue Huang and Jun Zhao and Haijun Lv and Jian Tong and Yunhua Zhou and Yicheng Zou and Qipeng Guo and Tao Gui and Qi Zhang and Xuanjing Huang},
      year={2026},
      eprint={2601.14249},
      archivePrefix={arXiv},
      primaryClass={cs.CL},
      url={https://arxiv.org/abs/2601.14249}, 
}

@misc{yu2025dapoopensourcellmreinforcement,
      title={DAPO: An Open-Source LLM Reinforcement Learning System at Scale}, 
      author={Qiying Yu and Zheng Zhang and Ruofei Zhu and Yufeng Yuan and Xiaochen Zuo and Yu Yue and Weinan Dai and Tiantian Fan and Gaohong Liu and Lingjun Liu and Xin Liu and Haibin Lin and Zhiqi Lin and Bole Ma and Guangming Sheng and Yuxuan Tong and Chi Zhang and Mofan Zhang and Wang Zhang and Hang Zhu and Jinhua Zhu and Jiaze Chen and Jiangjie Chen and Chengyi Wang and Hongli Yu and Yuxuan Song and Xiangpeng Wei and Hao Zhou and Jingjing Liu and Wei-Ying Ma and Ya-Qin Zhang and Lin Yan and Mu Qiao and Yonghui Wu and Mingxuan Wang},
      year={2025},
      eprint={2503.14476},
      archivePrefix={arXiv},
      primaryClass={cs.LG},
      url={https://arxiv.org/abs/2503.14476}, 
}

@inproceedings{he-etal-2024-olympiadbench,
    title = "{O}lympiad{B}ench: A Challenging Benchmark for Promoting {AGI} with Olympiad-Level Bilingual Multimodal Scientific Problems",
    author = "He, Chaoqun  and
      Luo, Renjie  and
      Bai, Yuzhuo  and
      Hu, Shengding  and
      Thai, Zhen  and
      Shen, Junhao  and
      Hu, Jinyi  and
      Han, Xu  and
      Huang, Yujie  and
      Zhang, Yuxiang  and
      Liu, Jie  and
      Qi, Lei  and
      Liu, Zhiyuan  and
      Sun, Maosong",
    editor = "Ku, Lun-Wei  and
      Martins, Andre  and
      Srikumar, Vivek",
    booktitle = "Proceedings of the 62nd Annual Meeting of the Association for Computational Linguistics (Volume 1: Long Papers)",
    month = aug,
    year = "2024",
    address = "Bangkok, Thailand",
    publisher = "Association for Computational Linguistics",
    url = "https://aclanthology.org/2024.acl-long.211/",
    doi = "10.18653/v1/2024.acl-long.211",
    pages = "3828--3850"
}

@misc{yang2025qwen3technicalreport,
      title={Qwen3 Technical Report}, 
      author={An Yang and Anfeng Li and Baosong Yang and Beichen Zhang and Binyuan Hui and Bo Zheng and Bowen Yu and Chang Gao and Chengen Huang and Chenxu Lv and Chujie Zheng and Dayiheng Liu and Fan Zhou and Fei Huang and Feng Hu and Hao Ge and Haoran Wei and Huan Lin and Jialong Tang and Jian Yang and Jianhong Tu and Jianwei Zhang and Jianxin Yang and Jiaxi Yang and Jing Zhou and Jingren Zhou and Junyang Lin and Kai Dang and Keqin Bao and Kexin Yang and Le Yu and Lianghao Deng and Mei Li and Mingfeng Xue and Mingze Li and Pei Zhang and Peng Wang and Qin Zhu and Rui Men and Ruize Gao and Shixuan Liu and Shuang Luo and Tianhao Li and Tianyi Tang and Wenbiao Yin and Xingzhang Ren and Xinyu Wang and Xinyu Zhang and Xuancheng Ren and Yang Fan and Yang Su and Yichang Zhang and Yinger Zhang and Yu Wan and Yuqiong Liu and Zekun Wang and Zeyu Cui and Zhenru Zhang and Zhipeng Zhou and Zihan Qiu},
      year={2025},
      eprint={2505.09388},
      archivePrefix={arXiv},
      primaryClass={cs.CL},
      url={https://arxiv.org/abs/2505.09388}, 
}

@misc{openai2025gptoss120bgptoss20bmodel,
      title={gpt-oss-120b \& gpt-oss-20b Model Card}, 
      author={OpenAI and : and Sandhini Agarwal and Lama Ahmad and Jason Ai and Sam Altman and Andy Applebaum and Edwin Arbus and Rahul K. Arora and Yu Bai and Bowen Baker and Haiming Bao and Boaz Barak and Ally Bennett and Tyler Bertao and Nivedita Brett and Eugene Brevdo and Greg Brockman and Sebastien Bubeck and Che Chang and Kai Chen and Mark Chen and Enoch Cheung and Aidan Clark and Dan Cook and Marat Dukhan and Casey Dvorak and Kevin Fives and Vlad Fomenko and Timur Garipov and Kristian Georgiev and Mia Glaese and Tarun Gogineni and Adam Goucher and Lukas Gross and Katia Gil Guzman and John Hallman and Jackie Hehir and Johannes Heidecke and Alec Helyar and Haitang Hu and Romain Huet and Jacob Huh and Saachi Jain and Zach Johnson and Chris Koch and Irina Kofman and Dominik Kundel and Jason Kwon and Volodymyr Kyrylov and Elaine Ya Le and Guillaume Leclerc and James Park Lennon and Scott Lessans and Mario Lezcano-Casado and Yuanzhi Li and Zhuohan Li and Ji Lin and Jordan Liss and Lily and Liu and Jiancheng Liu and Kevin Lu and Chris Lu and Zoran Martinovic and Lindsay McCallum and Josh McGrath and Scott McKinney and Aidan McLaughlin and Song Mei and Steve Mostovoy and Tong Mu and Gideon Myles and Alexander Neitz and Alex Nichol and Jakub Pachocki and Alex Paino and Dana Palmie and Ashley Pantuliano and Giambattista Parascandolo and Jongsoo Park and Leher Pathak and Carolina Paz and Ludovic Peran and Dmitry Pimenov and Michelle Pokrass and Elizabeth Proehl and Huida Qiu and Gaby Raila and Filippo Raso and Hongyu Ren and Kimmy Richardson and David Robinson and Bob Rotsted and Hadi Salman and Suvansh Sanjeev and Max Schwarzer and D. Sculley and Harshit Sikchi and Kendal Simon and Karan Singhal and Yang Song and Dane Stuckey and Zhiqing Sun and Philippe Tillet and Sam Toizer and Foivos Tsimpourlas and Nikhil Vyas and Eric Wallace and Xin Wang and Miles Wang and Olivia Watkins and Kevin Weil and Amy Wendling and Kevin Whinnery and Cedric Whitney and Hannah Wong and Lin Yang and Yu Yang and Michihiro Yasunaga and Kristen Ying and Wojciech Zaremba and Wenting Zhan and Cyril Zhang and Brian Zhang and Eddie Zhang and Shengjia Zhao},
      year={2025},
      eprint={2508.10925},
      archivePrefix={arXiv},
      primaryClass={cs.CL},
      url={https://arxiv.org/abs/2508.10925}, 
}

@misc{jiang2026trajectoryrefineddistillation,
      title={Trajectory-Refined Distillation}, 
      author={Li Jiang and Haoran Xu and Yichuan Ding and Amy Zhang},
      year={2026},
      eprint={2606.08432},
      archivePrefix={arXiv},
      primaryClass={cs.AI},
      url={https://arxiv.org/abs/2606.08432}, 
}

@misc{popescu2026loopedlanguagemodelsimprove,
      title={Looped Language Models Improve Compositional Tool Calling}, 
      author={Andrei Cristian Popescu and Haitz Sáez de Ocáriz Borde and Pietro Liò},
      year={2026},
      eprint={2608.18171},
      archivePrefix={arXiv},
      primaryClass={cs.AI},
      url={https://arxiv.org/abs/2608.18171}, 
}

@misc{gao2026looploopies,
      title={Loop the Loopies!}, 
      author={Zitian Gao and Yilong Chen and Yihao Xiao and Xinyu Yang and Ran Tao and Joey Zhou and Bryan Dai},
      year={2026},
      eprint={2607.16051},
      archivePrefix={arXiv},
      primaryClass={cs.CL},
      url={https://arxiv.org/abs/2607.16051}, 
}

@inproceedings{jain2025livecodebench,
  title={Livecodebench: Holistic and contamination free evaluation of large language models for code},
  author={Jain, Naman and Gu, Alex and Li, Wen-Ding and Yan, Fanjia and Zhang, Tianjun and Wang, Sida and Solar-Lezama, Armando and Sen, Koushik and Stoica, Ion},
  booktitle={International Conference on Learning Representations},
  volume={2025},
  pages={58791--58831},
  year={2025}
}

@inproceedings{xu2025kodcode,
  title={Kodcode: A diverse, challenging, and verifiable synthetic dataset for coding},
  author={Xu, Zhangchen and Liu, Yang and Yin, Yueqin and Zhou, Mingyuan and Poovendran, Radha},
  booktitle={Findings of the Association for Computational Linguistics: ACL 2025},
  pages={6980--7008},
  year={2025}
}

@article{li2026filter,
  title={Filter, then reweight: Rethinking optimization granularity in on-policy distillation},
  author={Li, Yuying and Zheng, Leqi and Yu, Yongzi and Zhou, Wenrui and Zhong, Xuchang and Hu, Xing and Jin, Jing and Yuan, Hangjie and Feng, Tao},
  journal={arXiv preprint arXiv:2606.02684},
  year={2026}
}

@inproceedings{yang2026reasoning,
  title={Which Reasoning Trajectories Teach Students to Reason Better? A Simple Metric of Informative Alignment},
  author={Yang, Yuming and Lai, Mingyoung and Zhao, Wanxu and Fan, Xiaoran and Xi, Zhiheng and Wu, Mingqi and Huang, Chiyue and Zhao, Jun and Lv, Haijun and Tong, Jian and others},
  booktitle={Proceedings of the 64th Annual Meeting of the Association for Computational Linguistics (Volume 1: Long Papers)},
  pages={42123--42150},
  year={2026}
}

@article{tavor2026rethinking,
  title={Rethinking selective knowledge distillation},
  author={Tavor, Almog and Ebenspanger, Itay and Cnaan, Neil and Geva, Mor},
  journal={arXiv preprint arXiv:2602.01395},
  year={2026}
}

@inproceedings{xie2026llm,
  title={Llm-oriented token-adaptive knowledge distillation},
  author={Xie, Xurong and Xue, Zhucun and Wu, Jiafu and Li, Jian and Wang, Yabiao and Hu, Xiaobin and Liu, Yong and Zhang, Jiangning},
  booktitle={Proceedings of the AAAI Conference on Artificial Intelligence},
  volume={40},
  number={40},
  pages={34070--34078},
  year={2026}
}

@article{lab2026nanbeige4,
  title={Nanbeige4. 2-3B: Unlocking Agentic Capabilities in a Compact Model},
  author={Lab, Nanbeige and Yang, Chen and Huang, Chengrui and Lan, Fufeng and Chen, Hanhui and Zhou, Hao and Song, Huatong and Cao, Jiaqi and Zhu, Jiaying and Niu, Jinlin and others},
  journal={arXiv preprint arXiv:2607.22083},
  year={2026}
}

@article{dehghani2018universal,
  title={Universal transformers},
  author={Dehghani, Mostafa and Gouws, Stephan and Vinyals, Oriol and Uszkoreit, Jakob and Kaiser, {\L}ukasz},
  journal={arXiv preprint arXiv:1807.03819},
  year={2018}
}

@article{geiping2026scaling,
  title={Scaling up test-time compute with latent reasoning: A recurrent depth approach},
  author={Geiping, Jonas and McLeish, Sean and Jain, Neel and Kirchenbauer, John and Singh, Siddharth and Bartoldson, Brian and Kailkhura, Bhavya and Bhatele, Abhinav and Goldstein, Tom},
  journal={Advances in Neural Information Processing Systems},
  volume={38},
  pages={41340--41391},
  year={2026}
}

@article{yao2026arloop,
  title={ARLoop: Fully-Open Pre-trained Looped Transformers with Attention Residuals},
  author={Yao, Yuekun and Du, Yupei and Zhu, Dawei and Sun, Huan},
  journal={arXiv preprint arXiv:2611.05234},
  year={2026}
}

@article{park2026loopus,
  title={LoopUS: Recasting Pretrained LLMs into Looped Latent Refinement Models},
  author={Park, Taekhyun and Lee, Yongjae and Kim, Dohee and Bae, Hyerim},
  journal={arXiv preprint arXiv:2605.11011},
  year={2026}
}

@article{marchenko2026closing,
  title={Closing the loop: Practical training recipes for looped language models},
  author={Marchenko, Andrei and Bezrukov, Viacheslav and Kashurin, Oleg and Fedorova, Inessa and Bocharov, Dmitry and Shakhvalieva, Yuliana and Tikhonova, Maria and Ternovskii, Valerii},
  journal={arXiv preprint arXiv:2610.00673},
  year={2026}
}

@inproceedings{yang2026loopcoder,
  title={LoopCoder: Scaling Code Intelligence via Looped Language Models},
  author={Yang, Jian and Zhang, Wei and Guo, Shuyue and Li, Yizhi and Chai, Linzheng and Ye, Zhengmao and Liu, Shukai and Song, Yuyang and Wu, Jiajun and Liu, Che and others},
  booktitle={Findings of the Association for Computational Linguistics: ACL 2026},
  pages={16209--16223},
  year={2026}
}

@article{shen2026training,
  title={Training-trajectory-aware token selection},
  author={Shen, Zhanming and Hu, Jiaqi and Qin, Zeyu and Chen, Hao and Ye, Wentao and Huang, Zenan and Zhuang, Yihong and Lu, Guoshan and Zhou, Junlin and Zhao, Junbo},
  journal={arXiv preprint arXiv:2601.10348},
  year={2026}
}

@misc{patiño2025_unlocking_on_policy_distillation_for_any_model_family,
  title={Unlocking On-Policy Distillation for Any Model Family},
  author={Carlos Miguel Patiño and Kashif Rasul and Quentin Gallouédec and Ben Burtenshaw and Sergio Paniego and Vaibhav Srivastav and Thibaud Frere and Ed Beeching and Lewis Tunstall and Leandro von Werra and Thomas Wolf},
  year={2025},
  howpublished={\url{https://huggingface.co/spaces/HuggingFaceH4/on-policy-distillation}},
  
}

@inproceedings{ho2023large,
  title={Large language models are reasoning teachers},
  author={Ho, Namgyu and Schmid, Laura and Yun, Se-Young},
  booktitle={Proceedings of the 61st annual meeting of the association for computational linguistics (volume 1: long papers)},
  pages={14852--14882},
  year={2023}
}

@article{wang2020gradient,
  title={Gradient vaccine: Investigating and improving multi-task optimization in massively multilingual models},
  author={Wang, Zirui and Tsvetkov, Yulia and Firat, Orhan and Cao, Yuan},
  journal={arXiv preprint arXiv:2010.05874},
  year={2020}
}
\bibliographystyle{iclr2027_conference}

\clearpage
\appendix
\section{Prompts}
\label{app:prompts}

\subsection*{Prefix-continuation prompts}

\paragraph{System message}
\begin{quote}\small\ttfamily\raggedright
You continue half-written working. The text you are given ends mid-thought and you carry it on in
the same voice it is already in: informal, first person, working things out on the page.

\medskip
You never restructure it. No section headings, no numbered steps, no restating the problem, no
converting inline arithmetic into display equations, no complexity analysis. Messy is correct here
--- doubling back, noticing an error and fixing it in place, saying ``wait, that's wrong'' are all
part of the voice.

\medskip
You show work rather than describe it. Writing out the algebra is the task; commenting on whether
the work so far is good, or referring to whoever wrote it, is not.
\end{quote}

\paragraph{User message for math.}
\begin{quote}\small\ttfamily\raggedright
Solve this problem. Work in first person, think step by step, and show your working as you go ---
including any wrong turns you take and how you recover from them.

\medskip
End with the final answer in \verb|\boxed{}| and STOP IMMEDIATELY after it. Nothing may follow the
box.

\medskip
Problem:\\
\{problem\}
\end{quote}

\paragraph{User message for code.}
\begin{quote}\small\ttfamily\raggedright
Solve this problem. Work in first person, think step by step, and show your working as you go ---
including any wrong turns you take and how you recover from them.

\medskip
Finish with the complete solution as a single, self-contained Python module in a fenced code block
(\verb|```python ... ```|), including every import and helper it needs to run on its own. Keep the
reasoning as prose before it. The module must define \verb|`{entry}`| with exactly that name,
because the tests import it by name.

\medskip
Problem:\\
\{problem\}
\end{quote}

\paragraph{Length note.}
\begin{quote}\small\ttfamily\raggedright
You have already written about \{n\_done\} characters of this. Carrying it through to the answer at
the same level of detail should take roughly \{n\_min\}--\{n\_max\} more characters of actual
working. Much less than that means you summarised instead of continuing.
\end{quote}

\section{\rebuttal{Computational Cost and Efficiency Analysis}}
\label{app:computational_cost}

\rebuttal{
We analyze the empirical computational cost of LoopDistill
and compare it with KD, TRD, and OPD. We report token
consumption and GPU hours for both data preparation and
student training, and further investigate whether increasing
the computational budget of conventional KD can achieve
comparable improvements.
}

\subsection{Token Consumption and GPU Hours}

We compare the computational costs of KD, OPD, TRD, and
\ourmethod using Qwen3-30B-A3B as the teacher and
Ouro-2.6B-Base as the student over three training epochs.
We report token consumption and GPU hours for both data
preparation and student training in \Cref{tab:token_cost,tab:gpu_cost}.

\begin{table}[t]
\centering
\caption{
Token consumption comparison with Qwen3-30B-A3B as the
teacher. All values are reported in millions of tokens (M).
}
\label{tab:token_cost}
\small
\begin{adjustbox}{max width=\linewidth}
\begin{tabular}{lrrrr}
\toprule
 & \textbf{KD} & \textbf{OPD} & \textbf{TRD}
 & \textbf{LoopDistill} \\
\midrule
\multicolumn{5}{l}{\textbf{Data preparation (once)}} \\
Student rollouts (generated)
& -- & -- & 61.4M & 125.0M \\
Teacher generation (generated)
& 71.4M & -- & 39.8M & 69.8M \\
\midrule
\multicolumn{5}{l}{\textbf{Student training}} \\
Student rollouts / epoch (generated)
& -- & 59.6M & -- & -- \\
Teacher scoring / epoch (read)
& -- & 59.6M & -- & -- \\
Training tokens / epoch
& 39.3M & 59.6M & 21.6M & 57.5M \\
\midrule
\multicolumn{5}{l}{\textbf{Totals}} \\
\textbf{Tokens generated}
& \textbf{71.4M} & \textbf{178.8M}
& \textbf{101.2M} & \textbf{194.8M} \\
\textbf{Tokens trained (3 epochs)}
& \textbf{117.9M} & \textbf{178.8M}
& \textbf{64.8M} & \textbf{172.4M} \\
\bottomrule
\end{tabular}
\end{adjustbox}
\end{table}

\begin{table}[t]
\centering
\caption{
Computational cost comparison with Qwen3-30B-A3B as
the teacher. All values are reported in GPU hours.
}
\label{tab:gpu_cost}
\small
\begin{adjustbox}{max width=\linewidth}
\begin{tabular}{lrrrr}
\toprule
 & \textbf{KD} & \textbf{OPD} & \textbf{TRD}
 & \textbf{LoopDistill} \\
\midrule
\multicolumn{5}{l}{\textbf{Data preparation (once)}} \\
Student rollouts
& -- & -- & 26.1 & 46.5 \\
Teacher generation
& 9.3 & -- & 10.7 & 10.2 \\
\textbf{Total data preparation}
& \textbf{9.3} & \textbf{--}
& \textbf{36.8} & \textbf{56.7} \\
\midrule
\multicolumn{5}{l}{\textbf{Student training}} \\
Student rollouts / epoch
& -- & 38.3 & -- & -- \\
Teacher scoring / epoch
& -- & 4.3 & -- & -- \\
Gradient updates / epoch
& 5.3 & 10.0 & 2.9 & 8.7 \\
\textbf{Training / epoch}
& \textbf{5.3} & \textbf{52.6}
& \textbf{2.9} & \textbf{8.7} \\
Training (3 epochs)
& 15.9 & 157.8 & 8.7 & 26.0 \\
\midrule
\textbf{Total GPU hours}
& \textbf{25.2} & \textbf{157.8}
& \textbf{45.5} & \textbf{82.7} \\
\bottomrule
\end{tabular}
\end{adjustbox}
\end{table}

As shown in \Cref{tab:token_cost,tab:gpu_cost},
\ourmethod incurs higher computational costs than KD and TRD,
primarily due to depth-specific trajectory construction.
Unlike OPD, which repeatedly generates student rollouts
and obtains teacher feedback during training, \ourmethod
constructs supervision targets only once during offline
data preparation.
Consequently, \ourmethod requires 47.6\% fewer GPU hours
than OPD (82.7 vs.\ 157.8) over three training epochs
while achieving better downstream performance.

\subsection{\rebuttal{Performance Versus Computational Cost}}

\rebuttal{
To investigate whether increased computation alone explains
LoopDistill's improvements, we evaluate KD with three
teacher-generated trajectories per problem, increasing
its generation budget from 71.4M to 214.2M tokens.
This exceeds LoopDistill's 194.8M generated tokens.
Table~\ref{tab:cost_performance} compares downstream
performance under these different computational budgets.
}

\begin{table}[t]
\centering
\caption{
Performance versus generation cost with Qwen3-30B-A3B
as the teacher and Ouro-2.6B-Base as the student.
Generation counts refer to mathematical reasoning training.
We report mathematical reasoning accuracy (\%) and
LiveCodeBench v5 pass@1 (\%).
$^{*}$ denotes methods adapted for cross-tokenizer
distillation using Hugging Face's GOLD implementation.
}
\label{tab:cost_performance}
\small
\begin{adjustbox}{max width=\linewidth}
\begin{tabular}{lrccccc}
\toprule
\textbf{Method} & \textbf{Gen. Tokens}
& \textbf{AIME24} & \textbf{AIME25}
& \textbf{AIME26} & \textbf{OlympiadBench}
& \textbf{LCBv5} \\
\midrule
Ouro-2.6B-Base & --
& 40.0 & 33.3 & 38.9 & 59.2 & 40.0 \\
KD (1 seed) & 71.4M
& 36.7 & 34.4 & 38.9 & 61.1 & 68.5 \\
KD (3 seeds) & 214.2M
& 41.1 & 37.8 & 37.8 & 60.9 & 69.0 \\
TRD$^{*}$ & 101.2M
& 46.7 & 36.7 & 40.0 & 59.7 & 68.3 \\
OPD$^{*}$ & 178.8M
& 48.9 & 41.1 & 32.2 & 56.4 & 19.4 \\
\textbf{LoopDistill (Ours)} & 194.8M
& \textbf{60.0} & \textbf{56.7}
& \textbf{60.0} & \textbf{67.0}
& \textbf{71.5} \\
\bottomrule
\end{tabular}
\end{adjustbox}
\end{table}

\rebuttal{
As shown in Table~\ref{tab:cost_performance},
despite tripling the teacher generation budget,
KD improves average AIME accuracy by only
2.2 percentage points (36.7\% to 38.9\%),
remaining 20.0 percentage points below LoopDistill (58.9\%).
Moreover, LoopDistill achieves this improvement while
using 9.1\% fewer generated tokens than KD with three seeds.
These results suggest that LoopDistill's gains arise
from more effective distillation rather than increased
computation alone.
}

\rebuttal{
Overall, LoopDistill requires more computation than
conventional KD and TRD but delivers substantially
stronger performance.
Compared with OPD, it achieves better performance
while using fewer GPU hours.
These results highlight the effectiveness of
student-aware target construction and multi-loop
supervision despite their additional computational cost.
}

\section{\rebuttal{Data Construction and Training-Data Statistics}}
\label{app:data_construction}

\rebuttal{
We provide additional implementation details for trajectory
construction and verification, including hyperparameter settings,
retained trajectory statistics, and training-data coverage.
Unless otherwise specified, the statistics are reported
using Qwen3-30B-A3B as the teacher.
}

\subsection{\rebuttal{Implementation Details}}

\rebuttal{
Table~\ref{tab:construction_settings} summarizes the key
hyperparameters and implementation choices used in
student rollout generation, teacher rewriting, verification,
and multi-loop supervision.
}

\begin{table}[t]
\centering
\caption{
Implementation settings for trajectory construction
and verification with Qwen3-30B-A3B as the teacher.
}
\label{tab:construction_settings}
\small
\begin{adjustbox}{max width=\linewidth}
\begin{tabular}{lp{0.65\linewidth}}
\toprule
\textbf{Setting} & \textbf{Implementation} \\
\midrule
Student rollout
& One draft per problem and depth; temperature 0.6;
maximum 16K tokens \\
Prefix selection
& First hesitation marker after 25\% of the draft;
otherwise, first paragraph break after the midpoint \\
Teacher generation
& Temperature 0.6; maximum 24K tokens;
up to two retries \\
Length-ratio threshold
& $[0.7, 1.5]$ \\
Branch-ratio threshold
& $[0.5, 2.0]$ \\
Acceptance criteria
& Correct and complete answer, valid final-answer
format, and no editorial artifacts \\
Fallback
& Verified teacher trajectory when no valid
continuation is obtained \\
Data filtering
& English-only; maximum 16K tokens \\
Per-depth loss weights
& Equal weights (1:1) for loops 3 and 4 \\
\bottomrule
\end{tabular}
\end{adjustbox}
\end{table}

\rebuttal{
For trajectory construction, we prioritize verified teacher
continuations from the selected student prefix and use
a verified teacher trajectory as fallback when no valid
continuation is obtained. The selected student prefix
is preserved and loss-masked during training.
Invalid or incomplete trajectories are discarded, and
overlength samples are removed rather than truncated.
}

\subsection{\rebuttal{Retained Trajectory Statistics}}

\rebuttal{
We report the number of accepted student-prefix
continuations and teacher fallbacks at each recurrent
depth in Table~\ref{tab:retained_trajectories}.
These statistics characterize the outcomes of the
trajectory-construction pipeline across different
recurrent depths. The number of accepted student-prefix continuations
increases with recurrent depth, while the number of
teacher fallbacks decreases. In particular, loop 4
retains 4,148 accepted continuations and 528 teacher
fallbacks, compared with 2,806 accepted continuations
and 1,692 fallbacks at loop 1. These statistics suggest
that student trajectories generated at later recurrent
depths more frequently admit valid teacher continuations
under our verification criteria.
}

\begin{table}[t]
\centering
\caption{
Retained trajectory statistics at different recurrent
depths with Qwen3-30B-A3B as the teacher.
}
\label{tab:retained_trajectories}
\small
\begin{adjustbox}{max width=\linewidth}
\begin{tabular}{ccc}
\toprule
\textbf{Depth}
& \textbf{Accepted Continuations}
& \textbf{Teacher Fallbacks} \\
\midrule
1 & 2,806 & 1,692 \\
2 & 3,815 & 814 \\
3 & 4,116 & 580 \\
4 & 4,148 & 528 \\
\bottomrule
\end{tabular}
\end{adjustbox}
\end{table}

\subsection{\rebuttal{Training-Data Coverage}}

\rebuttal{
All distillation methods start from the same problem pool,
built from the training split of DAPO-Math-8k-Stratified
(7,500 problems). After data decontamination and
deduplication, 6,971 problems remain, and after removing
non-English questions, 5,700 problems remain.
Different methods subsequently apply their respective
filtering requirements.
KD retains problems for which the teacher generates
a correct solution, whereas OPD does not require
correct teacher-generated trajectories because its
supervision is obtained through on-policy student
rollouts and teacher scoring. LoopDistill additionally
filters trajectories based on correctness, length-ratio,
and branch-ratio criteria.
}

\begin{table}[t]
\centering
\caption{
Training-data coverage across distillation methods
using Qwen3-30B-A3B as the teacher.
}
\label{tab:training_coverage}
\small
\begin{adjustbox}{max width=\linewidth}
\begin{tabular}{lcccc}
\toprule
\textbf{Setting}
& \textbf{KD}
& \textbf{OPD}
& \textbf{TRD}
& \textbf{LoopDistill} \\
\midrule
DAPO-Math-8k-Stratified (train split)
& 7,500 & 7,500 & 7,500 & 7,500 \\
After decontamination and deduplication
& 6,971 & 6,971 & 6,971 & 6,971 \\
After non-English filtering
& 5,700 & 5,700 & 5,700 & 5,700 \\
Training problems
& 4,920 & 5,700 & 4,917 & 4,676 \\
Training sequences / epoch
& 4,920 & 5,700 & 4,917 & 9,352 \\
\bottomrule
\end{tabular}
\end{adjustbox}
\end{table}

\rebuttal{
As shown in Table~\ref{tab:training_coverage},
the methods use the same initial problem pool but
retain different numbers of training problems due to
their respective filtering requirements.
LoopDistill uses fewer distinct training problems
than the baselines, while its larger number of
training sequences results from supervising both
loops 3 and 4 rather than introducing additional
problems.
}

\section{\rebuttal{Additional Experiment Results}}
\label{app:additional_results}

\subsection{\rebuttal{Additional Ablations on Depth-Specific Supervision}}
\label{app:additional_ablations}

\rebuttal{
We conduct three additional experiments to investigate
whether LoopDistill's improvements arise from
depth-specific target assignments, increased target
diversity, or multi-loop supervision.
}

\paragraph{\rebuttal{Shared and swapped supervision targets.}}
\rebuttal{
We compare LoopDistill with two variants:
\textit{Shared}, which uses the loop-4 rewrite to supervise
both loops 3 and 4, and \textit{Swap}, which uses the
loop-4 rewrite to supervise loop 3 and the loop-3 rewrite
to supervise loop 4. LoopDistill instead assigns each
rewrite to its corresponding depth.
All variants use the same training problems,
supervised depths, and training protocol.
As shown in \Cref{tab:shared_swap_qwen,tab:shared_swap_oss},
LoopDistill achieves the highest average AIME accuracy
under both teachers.
With Qwen3-30B-A3B, LoopDistill achieves 58.9\%,
compared with 50.0\% for Shared and 50.4\% for Swap.
With gpt-oss-20B, LoopDistill achieves 38.5\%,
compared with 33.7\% for Shared and 37.0\% for Swap.
These results support the importance of matching
supervision trajectories to their corresponding recurrent
depths, rather than merely providing multiple targets
or supervising multiple loops.
}

\begin{table}[t]
\centering
\caption{
Ablation of depth-specific target assignments with
Qwen3-30B-A3B as the teacher and Ouro-2.6B-Base
as the student. All values are accuracy (\%).
}
\label{tab:shared_swap_qwen}
\small
\begin{adjustbox}{max width=\linewidth}
\begin{tabular}{llcccc}
\toprule
\textbf{Method} & \textbf{Supervision Assignment}
& \textbf{AIME24} & \textbf{AIME25}
& \textbf{AIME26} & \textbf{OlympiadBench} \\
\midrule
\textbf{LoopDistill (Ours)}
& \makecell[cl]{
Loop 3: loop-3 rewrites \\
Loop 4: loop-4 rewrites}
& \textbf{60.0} & \textbf{56.7}
& \textbf{60.0} & \textbf{67.0} \\
\midrule
Shared
& \makecell[cl]{
Loop 3: loop-4 rewrites \\
Loop 4: loop-4 rewrites}
& 55.6 & 43.3 & 51.1 & 66.5 \\
\midrule
Swap
& \makecell[cl]{
Loop 3: loop-4 rewrites \\
Loop 4: loop-3 rewrites}
& 50.0 & 43.3 & 57.8 & 66.5 \\
\bottomrule
\end{tabular}
\end{adjustbox}
\end{table}

\begin{table}[t]
\centering
\caption{
Ablation of depth-specific target assignments with
gpt-oss-20B as the teacher and Ouro-2.6B-Base
as the student. All values are accuracy (\%).
}
\label{tab:shared_swap_oss}
\small
\begin{adjustbox}{max width=\linewidth}
\begin{tabular}{llcccc}
\toprule
\textbf{Method} & \textbf{Supervision Assignment}
& \textbf{AIME24} & \textbf{AIME25}
& \textbf{AIME26} & \textbf{OlympiadBench} \\
\midrule
\textbf{LoopDistill (Ours)}
& \makecell[cl]{
Loop 3: loop-3 rewrites \\
Loop 4: loop-4 rewrites}
& \textbf{42.2} & \textbf{33.3}
& \textbf{40.0} & \textbf{60.2} \\
\midrule
Shared
& \makecell[cl]{
Loop 3: loop-4 rewrites \\
Loop 4: loop-4 rewrites}
& 35.6 & 27.8 & 37.8 & 54.6 \\
\midrule
Swap
& \makecell[cl]{
Loop 3: loop-4 rewrites \\
Loop 4: loop-3 rewrites}
& 40.0 & \textbf{33.3}
& 37.8 & 54.9 \\
\bottomrule
\end{tabular}
\end{adjustbox}
\end{table}

\paragraph{\rebuttal{Effect of target diversity.}}
\rebuttal{
To investigate whether increased target diversity
explains the improvements, we strengthen conventional
KD by sampling three teacher-generated trajectories
per problem using different random seeds.
We compare this variant with standard KD using
one teacher trajectory per problem and LoopDistill.
As shown in \Cref{tab:diversity_qwen,tab:diversity_oss},
increasing the number of teacher-generated trajectories
yields limited improvements for conventional KD.
With Qwen3-30B-A3B, three-seed KD consumes more
generated tokens than LoopDistill
(214.2M vs.\ 194.8M), yet achieves substantially
lower average AIME accuracy (38.9\% vs.\ 58.9\%).
With gpt-oss-20B, three-seed KD achieves an average
AIME accuracy of 21.8\%, compared with 38.5\%
for LoopDistill.
These results suggest that increased target diversity
or generation budget alone cannot explain
LoopDistill's improvements.
}

\begin{table}[t]
\centering
\caption{
Effect of target diversity with Qwen3-30B-A3B
as the teacher and Ouro-2.6B-Base as the student.
All benchmark values are accuracy (\%).
}
\label{tab:diversity_qwen}
\small
\begin{adjustbox}{max width=\linewidth}
\begin{tabular}{lccccc}
\toprule
\textbf{Method} & \textbf{Gen. Tokens}
& \textbf{AIME24} & \textbf{AIME25}
& \textbf{AIME26} & \textbf{OlympiadBench} \\
\midrule
KD (1 seed)
& 71.4M & 36.7 & 34.4 & 38.9 & 61.1 \\
KD (3 seeds)
& 214.2M & 41.1 & 37.8 & 37.8 & 60.9 \\
\textbf{LoopDistill (Ours)}
& 194.8M
& \textbf{60.0} & \textbf{56.7}
& \textbf{60.0} & \textbf{67.0} \\
\bottomrule
\end{tabular}
\end{adjustbox}
\end{table}

\begin{table}[t]
\centering
\caption{
Effect of target diversity with gpt-oss-20B
as the teacher and Ouro-2.6B-Base as the student.
All values are accuracy (\%).
}
\label{tab:diversity_oss}
\small
\begin{adjustbox}{max width=\linewidth}
\begin{tabular}{lcccc}
\toprule
\textbf{Method}
& \textbf{AIME24} & \textbf{AIME25}
& \textbf{AIME26} & \textbf{OlympiadBench} \\
\midrule
KD (1 seed)
& 20.0 & 23.3 & 25.6 & 48.9 \\
KD (3 seeds)
& 21.1 & 22.2 & 22.2 & 50.8 \\
\textbf{LoopDistill (Ours)}
& \textbf{42.2} & \textbf{33.3}
& \textbf{40.0} & \textbf{60.2} \\
\bottomrule
\end{tabular}
\end{adjustbox}
\end{table}

\paragraph{\rebuttal{Intermediate-loop performance.}}
\rebuttal{
We further evaluate the outputs of both loops 3 and 4
to examine whether multi-loop supervision improves
intermediate recurrent depths rather than only the
final-loop readout.
We compare the unadapted student, conventional KD,
and LoopDistill using Qwen3-30B-A3B as the teacher.
As shown in \Cref{tab:intermediate_loop_results},
LoopDistill achieves an average loop-3 AIME accuracy
of 44.1\%, improving over the unadapted student
and conventional KD by 10.4 and 8.1 percentage
points, respectively.
The improvements are observed across all four benchmarks,
demonstrating that depth-specific supervision benefits
intermediate-loop outputs in addition to the final readout.
}

\begin{table}[th]
\centering
\caption{
Performance at different recurrent depths with
Qwen3-30B-A3B as the teacher and Ouro-2.6B-Base
as the student. All values are accuracy (\%).
}
\label{tab:intermediate_loop_results}
\small
\begin{adjustbox}{max width=\linewidth}
\begin{tabular}{lcccc}
\toprule
\textbf{Method}
& \textbf{AIME24} & \textbf{AIME25}
& \textbf{AIME26} & \textbf{OlympiadBench} \\
\midrule
No Distillation (loop 3)
& 35.6 & 33.3 & 32.2 & 55.8 \\
No Distillation (loop 4)
& 40.0 & 33.3 & 38.9 & 59.2 \\
\midrule
KD (loop 3)
& 36.7 & 36.7 & 34.4 & 62.5 \\
KD (loop 4)
& 36.7 & 34.4 & 38.9 & 61.1 \\
\midrule
\textbf{LoopDistill (loop 3)}
& \textbf{47.8} & \textbf{42.2}
& \textbf{42.2} & \textbf{63.5} \\
\textbf{LoopDistill (loop 4)}
& \textbf{60.0} & \textbf{56.7}
& \textbf{60.0} & \textbf{67.0} \\
\bottomrule
\end{tabular}
\end{adjustbox}
\end{table}

\begin{table}[th]
\centering
\caption{
Ablation of supervised recurrent depths with
Ouro-2.6B-Base as the student and Qwen3-30B-A3B
as the teacher. All values are reported as accuracy (\%).
}
\label{tab:loop_selection}
\small
\begin{adjustbox}{max width=\linewidth}
\begin{tabular}{lcccc}
\toprule
\textbf{Supervised Loops}
& \textbf{AIME24}
& \textbf{AIME25}
& \textbf{AIME26}
& \textbf{OlympiadBench} \\
\midrule
\textbf{3+4 (Ours)}
& \textbf{60.0} & \textbf{56.7}
& \textbf{60.0} & \textbf{67.0} \\
2+4 & 55.6 & 48.9 & 54.4 & 66.0 \\
1+4 & 54.4 & 50.0 & 55.6 & 66.7 \\
1+2+4 & 52.2 & 42.2 & 48.9 & 65.4 \\
1+3+4 & 52.2 & 44.4 & 51.1 & 65.6 \\
2+3+4 & 46.7 & 44.4 & 55.6 & 65.3 \\
1+2+3+4 & 42.2 & 48.9 & 47.8 & 64.4 \\
\bottomrule
\end{tabular}
\end{adjustbox}
\end{table}

\rebuttal{
Overall, these additional experiments support
the effectiveness of matching student-aware reasoning
targets to their corresponding recurrent depths,
rather than simply increasing target diversity
or applying supervision at multiple depths.
}

\subsection{\rebuttal{Effect of Supervised Recurrent Depths}}
\label{app:supervised_depths}

\rebuttal{
We investigate the effect of supervising different
combinations of recurrent depths. As shown in
\Cref{tab:loop_selection}, supervising loops 3 and 4
achieves the highest accuracy across all four
mathematical reasoning benchmarks.
In contrast, supervising all four loops reduces average
AIME accuracy from 58.9\% to 46.3\%, a decrease of
12.6 percentage points.
These results suggest that supervising more recurrent
depths does not necessarily improve final-loop performance,
highlighting the importance of selecting appropriate
supervision depths.
}

\end{document}